\documentclass[pdflatex,iicol,sn-basic,Numbered]{sn-jnl}

\usepackage{graphicx}
\usepackage{multirow}
\usepackage{amsmath,amssymb,amsfonts}
\usepackage{booktabs}
\usepackage{xcolor}
\usepackage[title]{appendix}

\begin{document}

\title[TACT: Tracking Asking Cost over Time]{TACT: Tracking Asking Cost over Time for Personalized Clarification in Human--Robot Interaction}

\author*[1]{\fnm{Chenming} \sur{Ge}}\email{chenmg93@uw.edu}
\author[1]{\fnm{Fan} \sur{Zhang}}\email{fanz23@uw.edu}

\affil[1]{\orgdiv{Global Innovation Exchange}, \orgname{University of Washington}, \orgaddress{\city{Bellevue}, \state{WA}, \country{USA}}}

\abstract{Asking a user to clarify an ambiguous instruction costs the user attention, and this cost changes with the moment. The same question may be welcome on a relaxed Sunday afternoon, intrusive on a busy Monday morning, and unnecessary when the user's routine already determines the answer. Existing approaches to deciding when a robot should ask, including value-of-information methods, treat the human cost of being asked as a constant chosen by the designer. In this paper, we model this cost as a function of the user's state and context and propose \textbf{TACT} (Tracking Asking Cost over Time), a framework that learns it from the user's feedback on ordinary interactions. TACT decomposes the utility of asking into two factors. The \emph{necessity} of a question is low when context such as a habit already resolves the ambiguity, and the user's \emph{receptivity} to interruption depends on their emotional state and the time. We use a lightweight reward model over a frozen sentence encoder to predict both utilities, and the robot asks when the predicted utility of asking is higher. The model is retrained between interactions in seconds on a CPU. We evaluate TACT on a synthetic benchmark whose ground-truth utilities are known for every scenario. TACT makes better ask-or-act decisions than tabular and learned fixed-cost baselines. It also learns user habits, keeps its decision quality on paraphrased commands and new context variables, and learns a distinct policy for different simulated users.
}


\maketitle

\section{Introduction}\label{sec:intro}

\begin{figure*}[t]
\centering
\includegraphics[width=0.68\textwidth]{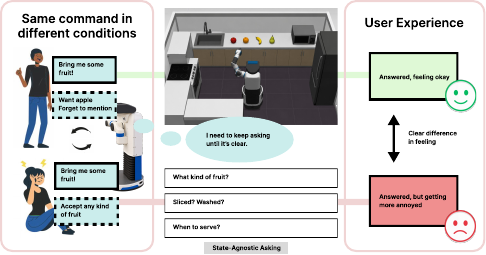}
\caption{Two users in different states issue the same command, and a state-agnostic policy asks both the same questions.}\label{fig:problem}
\end{figure*}

People rarely give a robot fully specified instructions, and they are not equally willing to clarify them at every moment. A user who asks a kitchen robot for fruit may welcome a question about which fruit on a relaxed Sunday afternoon, find the same question intrusive on a busy Monday morning, and not need it at all on a Saturday, when fruit always means apples. Existing methods for deciding when a robot should ask focus on whether the answer is informative, and they treat the human cost of being asked as a constant that is set by the designer or applied uniformly across questions \citep{dong2026voi,he2026pact}. A robot that relies on such a constant poses the same questions to every user in every state (Fig.~\ref{fig:problem}).

In this paper, we model the cost of asking as a function of the user's state and context and propose \textbf{TACT} (Tracking Asking Cost over Time), a framework that learns this function for each user. TACT decomposes the utility of asking into the \emph{necessity} of the question, which captures whether the context still leaves the ambiguity unresolved, and the user's \emph{receptivity}, which captures whether the user is willing to be interrupted at that moment. Under this decomposition, the robot should ask only when necessity exceeds a threshold set by receptivity. TACT learns the combined effect of the two factors from the feedback that follows each ask-or-act decision, so learning requires no questions beyond the clarifications that the task already involves. The learner is also lightweight. A small reward model on top of a frozen sentence encoder predicts the utility of asking and of acting. The robot asks when the former is higher. The model shares what it learns across phrasings and contexts, which is difficult for a table of past interactions. It is also small enough to be retrained on the robot between interactions, where a multi-billion-parameter language model adapted to each user would be costly \citep{he2026pact}.

As a first step, we evaluate TACT on a controlled synthetic benchmark in which the ground-truth preference function, including habits that tie question topics to particular days and times, is fully specified, and user feedback is simulated from this function. This setting allows every decision to be compared with the optimal one and the amount of data that each learned effect requires to be measured directly. Experiments with real users will follow in future work.

The main contributions of this paper are:
\begin{enumerate}
\item We formulate the human cost of clarification as a function of the user's state and context. The utility of asking is the product of question necessity and user receptivity, so the ask-or-act decision reduces to a threshold that shifts with the user's state.
\item We propose TACT, a passive and lightweight framework that learns this utility from feedback on task-level clarification decisions, without dedicated preference queries. It trains 254K parameters ($0.23\%$ of its frozen sentence encoder), accommodates a new context variable with a few hundred additional parameters, and keeps each user's preferences in one small model that can be exported or deleted. Our experiments assume graded feedback, and five feedback levels suffice (Appendix~\ref{app:binary}).
\item We show on this benchmark that TACT matches a tabular preference learner within a few dozen interactions, outperforms it at the larger budgets we tested, and reaches less than half the tabular regret after a few hundred interactions. TACT learns user habits, keeps its decision quality on paraphrased commands and under new context variables, and learns a distinct policy for different simulated users.
\end{enumerate}

Code and data are available at \url{https://github.com/Ghosty2003/TACT}.

\section{Related Work}\label{sec:related}

\subsection{When to Ask}

Early systems for robot clarification resolved every detected ambiguity through dialogue \citep{park2023clara,oyama2025exophora}. Uncertainty-based methods made the when-to-ask decision explicit by asking when an LLM planner's calibrated uncertainty is high \citep{ren2023knowno} or by training embodied agents to ask as rarely as possible \citep{ramrakhya2025asktoact,singh2022ask4help}. Value-of-information (VoI) methods ask when the expected gain from the answer exceeds the cost of asking, where this cost is a scalar set by the designer \citep{dong2026voi,nguyen2026revoir}. Closest to our setting, PACT \citep{he2026pact} learns an ask-or-act policy for cross-day assistance and asks when the accumulated context is insufficient. Its decision is purely epistemic, and its utility metric assigns the same cost to every question, a simplification that its authors acknowledge. In embodied goal inference, questions have been gated by a hand-set interruption cost that decays with the time since the last question \citep{ghose2026goalinference}. The cost that robot interruptions impose on human teammates has also been measured empirically, and combining such costs with information gain has been named as an open direction \citep{mannem2023interruptions}. Our work differs from these methods in that the cost of asking is learned as a function of the user's state and context.

\subsection{Preference Learning for Personalization}

TACT learns a reward model from feedback \citep{christiano2017rlhf} and requires no subsequent policy-optimization stage such as DPO \citep{rafailov2023dpo}, because its decision rule follows directly from the utility decomposition. In HRI, \citet{maroto2024personalizing} learn activity preferences with tabular bandits, and \citet{gucsi2020ask} elicit preferences under an annoyance budget. Both approaches acquire preferences through dedicated ratings or queries, which are themselves interruptions. TACT instead learns from feedback on the clarification decisions that the task already requires. Its parametric model shares information across paraphrases and sparse context combinations, which is difficult for a table (Secs.~\ref{sec:budget} and~\ref{sec:robust}). In language models, personalized RLHF conditions a shared reward model on an inferred user representation \citep{poddar2024vpl,nam2026plus}. Our model is instead kept separately for each user and conditioned on observable state.

\subsection{Interruptibility and Receptivity}\label{sec:rel:recept}

Interruptibility has long been predicted from contextual cues such as time of day \citep{fogarty2005interruptibility}, and personalized models of interruption cost date back to BusyBody \citep{horvitz2004busybody}. Research on just-in-time adaptive interventions defines receptivity as a person's ability and willingness to engage with an interruption at a given moment \citep{nahumshani2018jitai,kunzler2019receptivity}. Mood itself also varies with day and time \citep{golder2011mood}. Smartphone context predicts receptivity well enough that prompts delivered at predicted receptive moments raise response rates \citep{mishra2021receptivity}, proactive assistants adapt the timing of their initiations to each user \citep{wang2026eopa}, and robots recognize interruptibility from pose and gaze \citep{banerjee2017temporal}. These works decide when an interruption is tolerable, while TACT weighs this tolerance against the need for a specific question. Robot assistance has also been framed as a trade-off between the utility of help and its social cost \citep{ramnauth2024help}, and individual and contextual factors have been modeled in people's willingness to help a robot \citep{nanavati2021helpfulness}. In both works, the cost is specified by hand. Closest to our use of user state as a learning signal, EMPATHIC \citep{cui2020empathic} maps human facial reactions to task statistics for task learning. TACT uses the user's state in a different role, as a factor in how much the user values being asked.

\section{Method}\label{sec:method}

\begin{figure*}[t]
\centering
\includegraphics[width=0.9\textwidth]{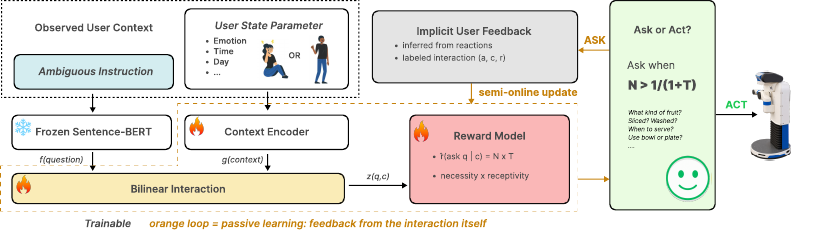}
\caption{TACT architecture and semi-online learning loop.}\label{fig:method}
\end{figure*}

\subsection{Problem Formulation}\label{sec:formulation}

We first define the decision that TACT makes. A robot receives an ambiguous instruction and must either ask a clarification question or act on its best interpretation (Fig.~\ref{fig:method}). The candidate actions are $\mathcal{A} = \{\texttt{act}\} \cup \{\texttt{ask}(q_1), \dots, \texttt{ask}(q_k)\}$, and the context $c = (e, d, t)$ consists of the user's emotion $e$, the day of week $d$, and the time of day $t$. In deployment, $e$ would be provided by an upstream perception model (Sec.~\ref{sec:discussion}), and the context can be extended with further variables.

We then model the user's utility for each action in terms of two factors. The utility of being asked is
\begin{equation}
u^*(\texttt{ask}(q) \mid c) \;=\; N(c)\, \cdot\, T(c),
\label{eq:decomp}
\end{equation}
where the \emph{necessity} $N(c) \in [0,1]$ is the probability that the ambiguity remains unresolved in context $c$, and the \emph{receptivity} $T(c) \in [0,1]$ is the user's willingness to be interrupted at that moment. A habit drives necessity toward zero. If the user always eats apples on Saturdays, for instance, a question about fruit on a Saturday adds little, whatever the user's mood. The utility of acting is $u^*(\texttt{act} \mid c) = 1 - N(c)$, which is high when the intended meaning is already clear. TACT decides only whether to ask. The content of an action comes from the robot's interpretation module, such as a planner that draws on past interactions, and the feedback on acting tells TACT whether that interpretation is correct in the current context. Habits are learned through this feedback.

The way each context variable enters these two factors follows prior work on receptivity (Sec.~\ref{sec:rel:recept}), and it is also how we construct the simulated users in our benchmark (Sec.~\ref{sec:bench}). We treat emotion as the user's \emph{internal state}, which acts on receptivity directly, and day and time as \emph{contextual factors}, which act indirectly. These factors influence receptivity through the user's availability, since a Monday morning tends to be busier than a Sunday afternoon. They also influence necessity through routines, because habits are tied to particular days and times. Context variables added later, such as location, enter the model through the same two classes (Sec.~\ref{sec:ext}).

Comparing the two utilities gives the optimal decision rule:
\begin{equation}
\texttt{ask} \;\iff\; N(c) \;>\; \frac{1}{1 + T(c)}.
\label{eq:boundary}
\end{equation}
The threshold lies between $\tfrac{1}{2}$ and $1$. A fully receptive user ($T{=}1$) should be asked whenever the ambiguity is more likely unresolved than not, and as receptivity falls the threshold approaches $1$, so that only the most necessary questions remain worth asking. The same question can thus be worth asking in one context and not in another. We refer to the portion of the asking utility lost to the user's state, $C_{\mathrm{ask}}(c) = N(c)\,(1 - T(c))$, as the \emph{asking cost}. It takes the place of the fixed interruption cost in value-of-information methods and varies with the user's state and context.

This formulation has a direct consequence for the design of the learner. The robot never observes $N$ and $T$ separately, and the decision depends only on their product, so TACT learns the utility of each action directly without separating the two factors.

\subsection{Reward Model}\label{sec:reward}

The reward model predicts the utility of an action in a given context. Because this utility depends on a small number of factors shared across questions and contexts, the model encodes the question and the context separately and shares its parameters across all their combinations. As Fig.~\ref{fig:method} shows, it consists of a question encoder, a context encoder, and an interaction term.

\textbf{Question encoder.} The question encoder represents what the robot would say. The action text, which is either a candidate question or the fixed string \emph{``(no question, act directly)''}, is embedded by a frozen BERT-base sentence encoder trained for semantic similarity \citep{devlin2019bert,reimers2019sbert}. Mean pooling over the last-layer token vectors gives $f(a) \in \mathbb{R}^{768}$, and each text is encoded once and cached.

\textbf{Context encoder.} The context encoder represents the user's current situation. Emotion, day, and time are mapped to learned embeddings of 16, 8, and 8 dimensions, which a two-layer MLP combines into $g_\psi(c) \in \mathbb{R}^{64}$.

\textbf{Interaction term.} The interaction term captures effects that depend on a particular question in a particular context, such as a habit that links one topic to one day and time. It is a rank-16 bilinear product of the two representations,
\begin{equation}
b(a, c) \;=\; \left(U^{\top} f(a)\right) \odot \left(V^{\top} g_\psi(c)\right) \in \mathbb{R}^{16},
\label{eq:bilinear}
\end{equation}
where $U \in \mathbb{R}^{768 \times 16}$, $V \in \mathbb{R}^{64 \times 16}$, and $\odot$ denotes element-wise multiplication.

The three representations are combined into a single utility estimate. They are concatenated and passed to an MLP with layers of 256, 64, and 1 units, dropout $0.2$, and a sigmoid output:
\begin{equation}
\hat r_\theta(a, c) \;=\; \sigma\!\left( \mathrm{MLP}_\theta\!\left( \left[\, f(a)\, ;\; g_\psi(c)\, ;\; b(a, c) \,\right] \right) \right).
\label{eq:reward}
\end{equation}
All components except the frozen encoder are trained jointly with an MSE loss on the feedback collected so far, where each scenario contributes one training row for asking and one for acting. The trainable components have 254K parameters, $0.23\%$ of the size of the frozen encoder. Training uses Adam with a learning rate of $10^{-3}$ and minibatches of 16, for at most 100 epochs with early stopping on the validation scenarios (patience 15, best weights restored). The encoder and the interaction term were selected on validation data before any test evaluation.

\subsection{Decision Rule}\label{sec:policy}

TACT applies the decision rule of Eq.~\eqref{eq:boundary} to the learned model by comparing the predicted utilities of asking and acting. For a scenario $c$, it selects the highest-scoring question $q^* = \arg\max_i \hat r_\theta(\texttt{ask}(q_i), c)$ and asks it if
\begin{equation}
\hat r_\theta(\texttt{ask}(q^*), c) \;>\; \hat r_\theta(\texttt{act}, c),
\label{eq:decision}
\end{equation}
and acts otherwise. The rule introduces no hyperparameters. In our benchmark each scenario offers a single candidate question, so the rule compares the utilities of asking that question and acting.

\subsection{Semi-Online Learning Loop}\label{sec:loop}

TACT alternates between interacting with the user and updating its reward model. After each round of about 50 interactions, the model is retrained on all feedback collected so far, starting from the previous weights with a fresh optimizer and using early stopping on held-out scenarios. Recent feedback is weighted more heavily so that the model can follow changes in the user's habits. Each training example is weighted by $0.5^{a/h}$, where $a$ is its age in rounds and $h = 2$ rounds is a half-life selected on separate validation seeds of a habit-drift stream (Appendix~\ref{app:drift}). An update takes $4.7 \pm 2.8$ seconds on a laptop CPU (Intel Core i9-13900HX), so it can run on the robot between interactions. Before the first update the model has no data, and TACT therefore asks in every scenario of the first round.

\section{Experimental Setup}\label{sec:setup}

\subsection{Synthetic Benchmark}\label{sec:bench}

We construct a synthetic benchmark that simulates a user whose preferences follow the formulation of Sec.~\ref{sec:formulation}. Each scenario pairs an ambiguous kitchen command and a candidate question with a context, and its ground-truth utilities are
\begin{align*}
r^*(\texttt{ask}) &= N(\mathrm{topic}, d, t)\, v(e)\, \mathrm{avail}(d, t) + \varepsilon,\\
r^*(\texttt{act}) &= 1 - N(\mathrm{topic}, d, t) + \varepsilon,
\end{align*}
with noise $\varepsilon \sim \mathcal{N}(0, 0.05^2)$ and clipping to $[0,1]$. The product $v(e)\,\mathrm{avail}(d, t)$ plays the role of the receptivity $T$. The benchmark has twelve kitchen topics in the style of AmbiK \citep{ivanova2025ambik}, each with three phrasings, one candidate question, and a base necessity between $0.70$ and $0.85$. Four habit rules, such as \emph{on Saturdays, fruit means apples}, lower the necessity of the matching topic to $0.10$ at the corresponding day and time. To make each habit learnable, every rule contributes 20 scenarios on its habit cells and 20 same-topic scenarios on other cells. The remaining scenarios are sampled uniformly. The context takes six emotions, seven days, and three times of day. The emotion valence $v(e)$ ranges from $0.25$ for angry to $0.95$ for happy, and the availability $\mathrm{avail}(d, t)$ is lowest on weekday mornings. Feedback on each interaction is simulated from these utilities. Since the true utility of every combination is known, each decision can be compared with the optimal one. We release the generator together with all constants.

\subsection{Evaluation Metrics}\label{sec:metrics}

We measure both the quality of TACT's decisions and the accuracy of its reward model. All experiments use 500 scenarios with a fixed 70/15/15 split into training, validation, and test sets, and we report the mean and standard deviation over 5 random seeds. Each scenario carries utility labels for both asking and acting, so every training scenario informs both actions. Decisions are evaluated by their \emph{regret}, the utility lost relative to the optimal decision, $\mathbb{E}[u^*(a_{\mathrm{oracle}}) - u^*(a_\pi)]$, and by their agreement with the optimal decision. \emph{Normalized} regret divides regret by that of the better constant policy, so that values below $1$ improve on both always-ask and never-ask. Reward models are evaluated by MSE, Spearman correlation, and pairwise accuracy, both on the test set and on the full grid of $12{\times}6{\times}7{\times}3$ combinations of topic, emotion, day, and time. To test robustness to wording, we hold out one phrasing per topic (\emph{unseen}) and write 24 harder paraphrases (\emph{hard}) that share almost no words with the training phrasings and are phrased as requests.

\subsection{Baselines}\label{sec:baselines}

The baselines represent the main alternatives for storing and using clarification preferences. (i) \emph{Tabular}: a lookup table indexed by topic, emotion, day, time, and action, which falls back to topic and then global averages for unseen combinations, following bandit-style preference learning \citep{maroto2024personalizing}. It is given the true topic of each question, which a deployed system would need a semantic parser to obtain. (ii) \emph{Text-keyed tabular}: the same table keyed by the question text. (iii) \emph{Learned constant cost}: a context-blind model scores the question, and the robot asks when this score exceeds a single learned cost, or one cost per emotion. This baseline is the fixed asking cost of VoI methods, learned from data. (iv) \emph{Always-ask}, \emph{never-ask}, and \emph{random}. The tabular baselines are deterministic and therefore have no seed variance.

All selection rules and success criteria were fixed before the corresponding experiments were run. With five seeds the smallest attainable Wilcoxon $p$-value is $0.0625$, so we report per-seed paired differences and the number of agreeing seeds in place of significance tests, except for the ten-user comparison in Sec.~\ref{sec:multiuser}.

\section{Results}\label{sec:results}

Unless stated otherwise, models are trained on $N{=}350$ scenarios.

\subsection{State-Dependent Asking Utility}\label{sec:rewardexp}

A learned, state-dependent asking utility makes better decisions than a constant asking cost learned from the same data, and the dependence on emotion that TACT learns is robust to label noise. We first compare TACT with baselines that learn a constant asking cost. A single learned cost reaches a regret of $0.121$ and six per-emotion costs reach $0.128$, while TACT reaches $0.036$ and outperforms both in 5 of 5 seeds. For reference, always-ask has a regret of $0.158$ and never-ask $0.157$. When TACT's act score is replaced by a single learned constant while its ask score is kept, regret stays at $0.034$. The improvement therefore comes from the state- and context-dependent utility of asking.

We then remove one context input at a time to see which parts of the context TACT relies on (Table~\ref{tab:ablation}). Emotion has the largest effect on grid accuracy. Without it, grid Spearman falls from $0.91$ to $0.35$, and test regret rises from $0.036$ to $0.047$. Removing day or time keeps overall accuracy high (Spearman $0.83$ and $0.81$) but loses the habits tied to these variables. For example, the error on the snack--Friday-evening habit rises from $0.0014$ to $0.059$ without the day input. Habit cells are an exception, where removing emotion does not hurt (error $0.0021$), because a habit drives necessity close to zero and Eq.~\eqref{eq:decomp} then makes the user's state nearly irrelevant.

\begin{table}[h]
\caption{Context-input ablation: grid metrics against the noise-free truth, and regret on the test scenarios.}\label{tab:ablation}
\footnotesize
\setlength{\tabcolsep}{3pt}
\begin{tabular}{@{}lcccc@{}}
\toprule
Variant & MSE $\downarrow$ & Spear.\ $\uparrow$ & Habit $\downarrow$ & Regret $\downarrow$ \\
\midrule
Full context & 0.0066 & 0.91 & 0.0148 & 0.036 \\
$-$ emotion & 0.0341 & 0.35 & 0.0021 & 0.047 \\
$-$ time of day & 0.0151 & 0.81 & 0.0429 & 0.045 \\
$-$ day of week & 0.0133 & 0.83 & 0.0320 & 0.054 \\
\botrule
\end{tabular}
\end{table}

The effect of emotion concentrates in the cells where it changes the optimal decision. Emotion changes the optimal decision in $75\%$ of (topic, day, time) combinations, and on these cells removing it doubles TACT's regret, from $0.030$ to $0.062$, in 5 of 5 seeds. An oracle that knows everything except emotion reaches a grid regret of $0.014$, against $0.050$ for the best constant policy, so emotion can account for up to $28\%$ of the attainable improvement in our benchmark. The cells that emotion decides are mostly those where asking and acting have similar value, while necessity decides the cases with large utility gaps. TACT's reliance on emotion follows the same division, with the largest effect on the emotion-sensitive cells and a smaller one on the mixed test set ($+0.011 \pm 0.023$). For users who weight other variables more heavily this division would shift, and Sec.~\ref{sec:multiuser} shows the model adapting to users with non-monotone affect.

Finally, the learned dependence on emotion is robust to noisy emotion labels. When up to $60\%$ of the training and validation emotion labels are flipped at random, test regret stays within seed noise ($0.029$ to $0.041$, against $0.036$), and grid Spearman declines gradually from $0.91$ to $0.57$. Because each flipped label is spread over the five other emotions, the correct label remains the most frequent one even at $60\%$ noise, so the signal is preserved.

\subsection{Reward Accuracy and Data Efficiency}\label{sec:accuracy}\label{sec:budget}

\begin{figure}[t]
\centering
\includegraphics[width=\columnwidth]{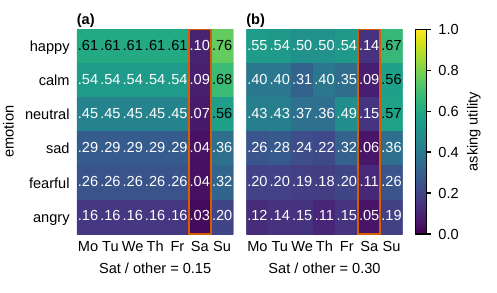}
\caption{(a) Ground-truth and (b) predicted asking utility over day of week and emotion for the fruit topic in the afternoon, rows ordered by valence.}\label{fig:heatmap}
\end{figure}

The reward model recovers both the general structure of the user's preferences and their habits, and it outperforms the tabular learner after a few dozen interactions. We first measure the accuracy of the model and then the amount of feedback it needs. With 350 training samples, the model reaches a grid MSE of $0.0066 \pm 0.0007$, a Spearman correlation of $0.911 \pm 0.005$, and a pairwise accuracy of $0.932 \pm 0.003$. As Fig.~\ref{fig:heatmap} shows, the learned utilities reproduce the structure of the ground truth. The predicted utility of the Saturday-fruit question falls to $0.30$ of its level on the other days (true value $0.15$), and the predictions follow emotional valence (Spearman $0.90$, averaged over days). Emotions with similar valence, such as calm and neutral, affect the utilities almost equally, so the model gains little from separating them. To quantify how well a habit is learned, we use the learning degree $L = (1 - \text{predicted ratio}) / (1 - \text{true ratio})$, where the ratio compares scores on the habit's cells with those on unaffected cells. $L{=}1$ means that the habit is fully learned, and $L{=}0$ means that it is ignored.

\begin{figure}[t]
\centering
\includegraphics[width=\columnwidth]{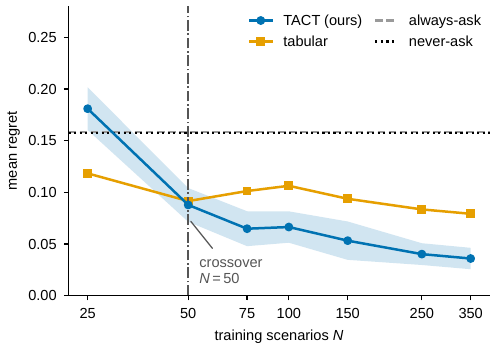}
\caption{Decision regret vs.\ number of training scenarios, trained once per budget. The always-ask and never-ask references overlap at this scale.}\label{fig:budget}
\end{figure}

Figure~\ref{fig:budget} shows how decision regret falls as the amount of training data grows, with the model trained once from scratch at each budget. At $N{=}25$ a model trained once has not yet captured the context effects (grid Spearman $0.20$) and does worse than always-ask, which is why the semi-online loop asks in every scenario before its first update. At $N{=}50$, TACT and the tabular learner are tied (paired difference $-0.004 \pm 0.016$). At each budget we tested from $N{=}75$ to $N{=}350$, TACT outperforms the tabular learner, and at $N{=}350$ its regret is less than half of the tabular regret. At this budget TACT agrees with the optimal decision in $80\%$ of test scenarios ($0.797 \pm 0.033$), against $61\%$ for the tabular learner. On the uniform grid, where habit cells are not overrepresented, its normalized regret is $0.71$, against $1.07$ for the tabular learner. The tabular learner's early competitiveness relies on access to the true topic. When it is keyed by the question text instead, its regret rises to the level of the constant policies ($0.157$) as soon as the wording changes.

Habits take longer to learn than the general effects of the context. At $N{=}150$ the model already ranks the grid well (Spearman $0.83$), while the Saturday-fruit habit is only partially learned ($L = 0.55 \pm 0.06$). It reaches $L = 0.81 \pm 0.05$ at $N{=}350$, from the $18$ Saturday-fruit scenarios in the training data.

\subsection{Generalization to Paraphrases and New Context Variables}\label{sec:robust}\label{sec:ext}

\begin{figure}[t]
\centering
\includegraphics[width=\columnwidth]{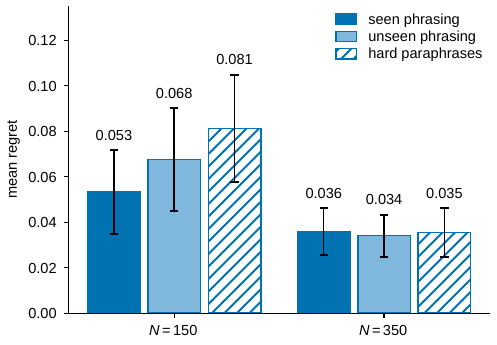}
\caption{Decision regret on seen phrasings, held-out phrasings, and hard paraphrases.}\label{fig:paraphrase}
\end{figure}

TACT keeps its decision quality on unseen wordings and in a larger context with the same architecture. At $N{=}350$, rephrasing a command leaves decision quality nearly unchanged. Regret on held-out phrasings is $0.034 \pm 0.009$, compared with $0.036 \pm 0.010$ on the original phrasings, and $4.5\%$ of decisions change. On hard paraphrases, regret is $0.035 \pm 0.011$ with $9.2\%$ of decisions changed (Fig.~\ref{fig:paraphrase}). Since regret stays about the same, the changed decisions are likely those where asking and acting have similar value. This robustness grows with data. The paired difference between hard and original phrasings is $+0.028 \pm 0.024$ at $N{=}150$ and close to zero at $N{=}350$ ($-0.001 \pm 0.011$).

We then add a new context variable to the same architecture. Location becomes a fourth variable at the cost of 536 additional parameters, and in the ground truth, being at the office multiplies receptivity by $0.3$. TACT recovers this rule, with a predicted office ratio of $0.34$ (true value $0.30$), and acts without asking in $88\%$ of office scenarios. Grid accuracy is nearly unchanged (MSE $0.0071$ against $0.0066$). TACT's normalized test regret moves only from $0.23$ to $0.25$, where each setting is normalized by its own best constant policy. The tabular learner, in contrast, now faces 378 contexts per topic instead of 126 and finds an exact match for $16\%$ of test scenarios instead of $25\%$. Its normalized regret rises from $0.50$ to $0.65$. A table needs data for every new combination of context values, while TACT shares its parameters across them. Appendix~\ref{app:sweep} extends the context to seven variables, where single-variable rules are still learned and TACT stays ahead of the tabular learner at each step from four to seven variables (grid regret ratio $0.42$ to $0.83$).
\subsection{Semi-Online Learning}\label{sec:semionline}

\begin{figure}[t]
\centering
\includegraphics[width=\columnwidth]{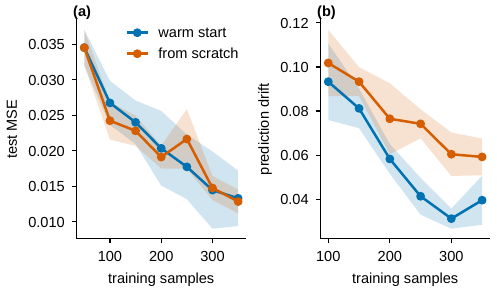}
\caption{Semi-online retraining over seven 50-sample rounds: (a) test MSE per round and (b) prediction drift between consecutive rounds, warm-start vs.\ from-scratch.}\label{fig:semionline}
\end{figure}

The semi-online loop learns as well as one-shot training, keeps its predictions stable from round to round, adapts when a habit changes, and works with coarser feedback. We run the full loop of Sec.~\ref{sec:loop}. Over seven rounds of 50 interactions, warm-start and from-scratch retraining reach the same accuracy (MSE $0.0133 \pm 0.0039$ and $0.0128 \pm 0.0017$), and warm-start changes its predictions less between rounds in 5 of 5 seeds (mean drift $0.058$ against $0.078$). Figure~\ref{fig:semionline} shows accuracy and stability over the rounds. After 350 interactions, the loop reaches a regret of $0.028 \pm 0.010$, comparable to training once on the same data ($0.036 \pm 0.010$).

When a habit expires, recency-weighted retraining adapts to the change in 5 of 5 seeds while retaining the user's other habits ($L = 1.04$). An $L$ above 1 means that the predicted effect slightly exceeds the true one. Appendix~\ref{app:drift} gives the details.

Coarser feedback is also sufficient. Five feedback levels match continuous labels (Appendix~\ref{app:binary}), and learning only from what each interaction reveals raises regret from $0.028$ to $0.034$ (Appendix~\ref{app:partial}).

\subsection{Personalization Across Users}\label{sec:multiuser}

TACT learns a distinct policy for each user, including users whose reactions differ from the common pattern. The results so far concern a single simulated user. We therefore create ten user profiles that differ in emotion valence, habits (4 rules drawn from a pool of 10), and availability, and train a separate model for each (5 seeds). Each user's emotion valences deviate from the default by up to $0.15$. Two of the users have non-monotone affect. For them, sadness raises receptivity (valence $0.85$).

\begin{figure}[t]
\centering
\includegraphics[width=\columnwidth]{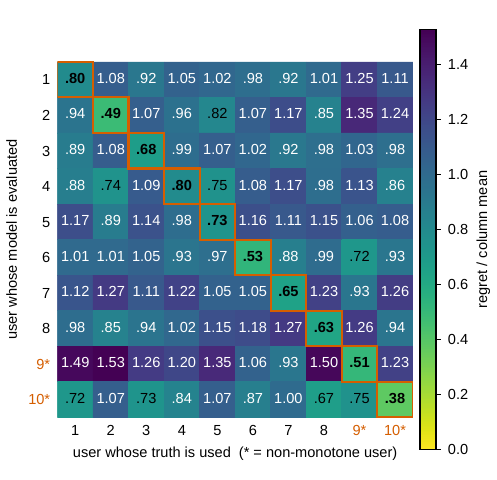}
\caption{Cross-user regret over ten simulated users: normalized grid regret of user $i$'s model under user $j$'s ground truth, divided by the column mean.}\label{fig:multiuser}
\end{figure}

Each model first learns its own user as well as in the single-user setting, with a mean grid Spearman of $0.93$ and a habit learning degree of $L = 0.80$. To verify that the models are personal, we evaluate every model under every user's ground truth (Fig.~\ref{fig:multiuser}). For 9 of the 10 users, the user's own model is the best of the ten, and for 10 of 10 users it outperforms the average of the other models (Wilcoxon test across users, $p = 0.002$). Normalized by each user's best constant policy, mean regret is $0.58$ for a user's own model and $0.98$ for the others' models. Figure~\ref{fig:multiuser} shows the same comparison with each column divided by its mean.

Since emotion enters the model as a categorical embedding, the model carries no assumption about how emotion affects receptivity. The two non-monotone users are consistent with this. Both of their models rank sadness above neutral and angry, as the users do, and their predictions on sad cells correlate with the truth at $0.83$ and $0.85$.

\section{Discussion and Conclusion}\label{sec:discussion}\label{sec:conclusion}

In this paper, we modeled the cost of asking a clarification question as a function of the user's state and context and proposed TACT, a framework that learns this function from feedback on ordinary interactions. We showed on a synthetic benchmark that TACT outperforms tabular and constant-cost baselines, generalizes to new wordings and context variables, and learns a distinct policy for each user. We now discuss the limitations of this work and directions for future investigation.

\textbf{Evaluation.} We validate TACT on simulated users whose ground-truth preferences are known, which allows every decision to be compared with the optimal one. Real users, however, differ in more ways than emotion valence, habits, and availability, and their state must be estimated by the robot. Even within our benchmark, a tabular variant that falls back to the (topic, day, time) mean, which matches how the habits are defined, does better on habit-rich data. Fine-grained differences between users are also learned less precisely than each user's overall pattern. A natural next step is to evaluate TACT in user studies on physical robots, with the user's state supplied by a perception model such as an interruptibility or engagement estimate.

\textbf{Feedback.} Our experiments simulate graded feedback on every interaction, and TACT remains effective when this feedback is reduced to five levels or to what each interaction reveals (Appendices~\ref{app:binary} and~\ref{app:partial}). In real interactions, however, feedback arrives as implicit cues, and binary signals alone do not suffice for TACT to learn habits. Future work will derive graded signals from cues such as response latency and corrections.

\textbf{Learning over time.} In our setup, scenarios arrive independently and TACT is retrained after every round on all the feedback collected so far, with recent feedback weighted more heavily. How much data an effect needs follows the two classes of Sec.~\ref{sec:formulation}. The internal state and broad contextual factors shape every interaction, so every scenario carries evidence about them and they are learned first. A rule that couples a contextual factor to particular topics is supported only by the scenarios it affects. When the coupling is strong, the few affected scenarios are enough, as for the Friday-evening snack habit, where the user's routine leaves a single answer. When the coupling is weak, the rule is not learned within our budgets, because most scenarios are simply unrelated to it (Appendix~\ref{app:sweep:diag}). TACT also still needs several rounds to adapt when a habit changes (Appendix~\ref{app:drift}), asks in every scenario before its first update, and performs worse than always-ask on topics it has never seen until feedback on them accumulates. The model also does not represent annoyance that accumulates within a conversation. Detecting habit changes to adapt faster, replaying rare contexts more often, and adding the recent history of questions to the context are natural extensions.

The above limitations notwithstanding, this work takes a step toward robots that learn when each user wants to be asked, by replacing the fixed asking cost of prior methods with a function that a lightweight model learns passively from everyday interactions.

\backmatter

\section*{Declarations}

\textbf{Funding} Not applicable.

\textbf{Conflict of interest} The authors declare no conflict of interest.

\textbf{Ethics approval and consent to participate} Not applicable. This study uses only synthetic data and involves no human participants.

\textbf{Consent for publication} Not applicable.

\textbf{Data availability} The synthetic generator, datasets, and ground-truth configuration are available at \url{https://github.com/Ghosty2003/TACT}.

\textbf{Code availability} \url{https://github.com/Ghosty2003/TACT}.

\textbf{Author contribution} C.G. conceived the study jointly with F.Z., designed the method, implemented the code, ran all experiments, and wrote the manuscript. F.Z. contributed to the conception of the study and to the course project from which this work originated. Both authors read and approved the final manuscript.

\begin{appendices}

\section{Scaling the Context Interface}\label{app:sweep}
\setcounter{table}{0}
\setcounter{figure}{0}

\subsection{Sweep from three to seven context variables}\label{app:sweep:dims}

We extend the context beyond location (Sec.~\ref{sec:ext}) with three further variables, each carrying a ground-truth rule, to find how far it can grow before TACT stops learning its rules. Guests present (\emph{companion}) and high \emph{ambient noise} both lower receptivity. The third variable, \emph{activity}, interacts with the topic. While the user is cooking, the necessity of kitchen-topic questions halves, which affects the act score as well. We measure each rule with the learning degree $L$ of Sec.~\ref{sec:accuracy}.

\begin{figure}[h]
\centering
\includegraphics[width=\columnwidth]{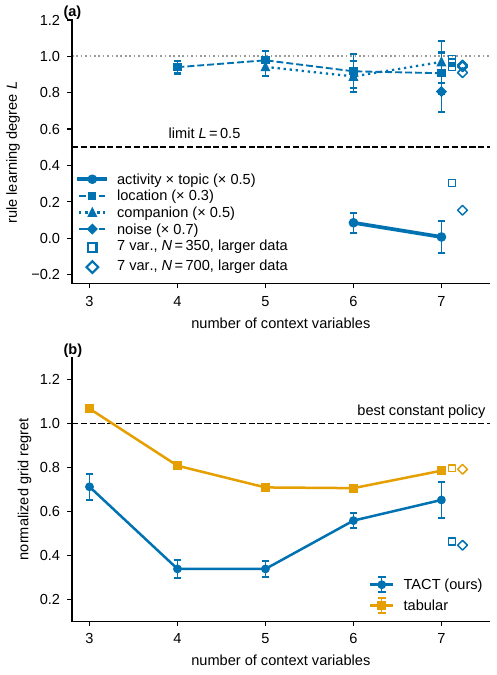}
\caption{Context-dimension sweep from three to seven variables: (a) rule learning degree $L$ per rule, with hollow markers for the seven-variable runs on the larger data draw, and (b) grid regret of TACT and the tabular baseline, normalized by the best constant policy of each tier.}\label{fig:sweep}
\end{figure}

Rules that depend on a single variable survive the growth of the context. As shown in Fig.~\ref{fig:sweep}, location and companion stay close to fully learned up to seven variables ($L \geq 0.89$), and noise reaches $L = 0.81$ at seven variables. TACT also stays ahead of the tabular baseline at each tier we tested, while the tabular key space grows from $1{,}512$ to $54{,}432$ cells. The activity$\times$topic rule, in contrast, is not learned at default sampling ($L \leq 0.09$ at six and seven variables on the default data draw). The model predicts the same score for cooking and non-cooking contexts, so it ignores the rule. On a larger data draw, doubling the training data does not change this (Table~\ref{tab:diag}).

\subsection{Diagnosis of the interaction rule}\label{app:sweep:diag}

The interaction rule is limited by the amount of evidence for it, and the information itself is present in the data. The rule affects the four kitchen-utensil topics while the user is cooking, which amounts to only 32 training scenarios at $N{=}350$, spread over the combinations of the other variables. The training labels nevertheless contain the rule, and a reference regressor that is given an explicit topic$\times$activity indicator learns it from the same scenarios ($L = 0.76$).

Evidence density and rule strength together decide whether the rule is learned. We vary the scope, strength, and density of the rule in a four-variable setting (Table~\ref{tab:diag}). The three dense variants provide about 70 affected scenarios at $N{=}350$, and the rule is learned ($L \geq 0.5$) in each of them. At the default density of 32, it is learned in none of the four variants. At $N{=}700$, 72 affected scenarios are spread over more combinations. Only the strong rule is then learned well above the threshold, and the original and fixed-act variants lie near it. Stronger rules need fewer scenarios. The Saturday-fruit habit, which sets necessity to $0.10$, is learned from only 18. Adding topic identity as an explicit input would close the gap, but it would reintroduce the topic parser that limits the tabular baseline. An important direction for future work is to collect evidence for such rules faster, for example by replaying rare contexts more often during retraining.

\begin{table}[h]
\caption{Learning degree $L$ of the activity$\times$topic rule, with four variables unless stated. Affected: number of affected training scenarios at $N{=}350$ / $700$.}\label{tab:diag}
\footnotesize
\setlength{\tabcolsep}{3pt}
\begin{tabular}{@{}lccc@{}}
\toprule
Rule variant & Affected & $N{=}350$ & $N{=}700$ \\
\midrule
Original, 7 var.\ (larger draw) & 32 / 72 & $0.30 \pm 0.15$ & $0.15 \pm 0.08$ \\
Original & 32 / 72 & $0.21 \pm 0.16$ & $0.49 \pm 0.25$ \\
Original, dense & 70 / 140 & $0.62 \pm 0.04$ & $0.83 \pm 0.03$ \\
Strong ($N{\to}0.10$) & 32 / 72 & $0.26 \pm 0.06$ & $0.83 \pm 0.16$ \\
Strong, dense & 70 / 140 & $0.70 \pm 0.04$ & $1.00 \pm 0.04$ \\
One topic & 15 / 24 & $0.30 \pm 0.20$ & $0.37 \pm 0.17$ \\
One topic, dense & 70 / 140 & $0.78 \pm 0.15$ & $0.89 \pm 0.07$ \\
Act score fixed & 32 / 72 & $0.29 \pm 0.15$ & $0.59 \pm 0.10$ \\
\botrule
\end{tabular}
\end{table}

\section{Habit Drift}\label{app:drift}
\setcounter{table}{0}
\setcounter{figure}{0}

We let the Saturday-fruit habit expire after round 3 of the semi-online loop, so that its cells revert to base necessity, and track adaptation to the new truth and retention of the user's other habits. In the default stream only 7 fruit-Saturday scenarios fall in the first three rounds, too few for the habit to be learned before it expires. We therefore use a denser stream in which 8 of every 50 scenarios are fruit-Saturday, and run the loop for 600 interactions after the habit expires. Adaptation is the number of interactions after the change until regret on the 18 affected cells falls below $0.05$, both the first time and permanently. Retention is the learning degree $L$ of the user's three other habits at the end of the stream (5 seeds).

\begin{figure}[h]
\centering
\includegraphics[width=\columnwidth]{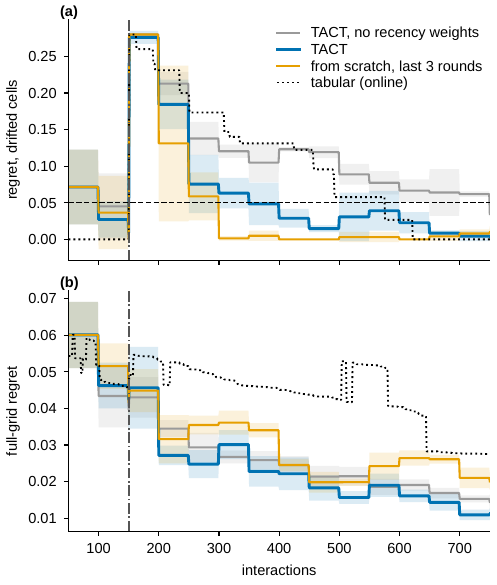}
\caption{Habit drift: (a) regret on the 18 cells of the expired habit under the truth at each point in time and (b) full-grid regret. The habit expires at interaction 150 (dash-dotted line), and the dashed line marks the adaptation target of $0.05$.}\label{fig:drift}
\end{figure}

Recency-weighted retraining adapts to the change while keeping the other habits. As shown in Fig.~\ref{fig:drift}, TACT adapts to the new truth in 5 of 5 seeds, first after 160 interactions on average and permanently after 320, and keeps its other habits ($L = 1.04$). It also has the lowest full-grid regret at the end of the stream ($0.011$, against $0.020$ for windowed retraining and $0.028$ for the tabular learner). Retraining from scratch on the last three rounds adapts faster, after 110 interactions on average, but forgets the other habits ($L = 0.16$). The same loop without recency weights keeps the other habits ($L = 0.98$) but needs 530 interactions to adapt, and the tabular learner with a constant learning rate needs 426 and keeps them at $L = 0.85$.

Two caveats apply. Before the change, the habit is acquired in four of the five seeds, while in the fifth its score ratio is only $0.75$ against a true $0.15$. The half-life was also selected on five separate seeds of this stream, so these results are not fully independent of the selection.

\section{Feedback Granularity}\label{app:binary}
\setcounter{table}{0}

The main experiments train on continuous utility labels. To see how coarse the feedback can be, we first replace each label with a binary accept signal drawn as $\mathrm{Bernoulli}(r^*)$ and train the reward model with binary cross-entropy, so that it predicts an acceptance probability. The decision rule and all other settings stay unchanged. Each budget is evaluated over three label draws and five seeds.

\begin{table}[h]
\caption{Test regret and Saturday-fruit learning degree $L$ with continuous and with binary labels.}\label{tab:binary}
\footnotesize
\setlength{\tabcolsep}{3pt}
\begin{tabular}{@{}lcccc@{}}
\toprule
$N$ & Continuous & Binary & $L$ cont. & $L$ binary \\
\midrule
350 & $0.036 \pm 0.010$ & $0.103 \pm 0.038$ & $0.81$ & $0.06$ \\
700 & $0.024 \pm 0.002$ & $0.049 \pm 0.013$ & $0.71$ & $0.05$ \\
1400 & $0.010 \pm 0.004$ & $0.052 \pm 0.007$ & $0.93$ & $-0.19$ \\
\botrule
\end{tabular}
\end{table}

Binary feedback alone is not enough for TACT to learn habits. As shown in Table~\ref{tab:binary}, binary feedback still reduces regret well below that of the constant policies, and TACT outperforms the tabular learner trained on the same binary labels in 29 of 30 runs at $N{=}700$ and $1400$. Its regret, however, levels off between $N{=}700$ and $1400$. At $N{=}1400$ it is about five times the continuous-label regret, and the Saturday-fruit habit is not learned at any of the budgets we tested. We attribute this to the rarity of habit cells. Each is visited only a few times, and a few binary draws carry too little information to separate a habit cell, where necessity is $0.10$, from an ordinary cell, where it is about $0.8$.

Five feedback levels are enough. Binary feedback is the extreme of a graded scale, so we also quantize the continuous rating to $K$ levels. With deterministic rounding, $K{=}5$ matches continuous training and $K{=}3$ does no worse. With unbiased randomized rounding, $K{=}5$ still matches (regret $0.026$, $L = 0.85$ at $N{=}350$), while $K{=}3$ fails at $N{=}350$ (regret $0.053$, $L = 0.12$) and has not caught up at $N{=}700$. The loss thus comes from the randomness that quantization adds, and a feedback channel with about five distinguishable levels, or three with little noise, suffices for TACT.

\section{Partial Feedback}\label{app:partial}
\setcounter{table}{0}

The main experiments label every training scenario for both candidates, while in deployment feedback follows the action taken. Feedback in deployment is asymmetric. A clarification question reveals both sides, since the user's reaction scores the interruption and their answer shows what acting on the default would have yielded, while acting reveals only how acting was received. We rerun the semi-online loop of Sec.~\ref{sec:loop}, including its first-round ask rule, under three feedback settings. Under \emph{full} feedback, both labels of every scenario are observed, as in the main experiments. Under \emph{ask-reveals} feedback, asking yields both labels and acting only the act label. Under \emph{strict bandit} feedback, only the label of the action taken is observed, and we also combine it with $\epsilon$-greedy exploration ($\epsilon = 0.1$). Early stopping uses fully labeled validation scenarios in all settings, which may understate the gaps slightly.

\begin{table}[h]
\caption{Partial feedback: test regret after 350 interactions, paired difference to full feedback, and Saturday-fruit learning degree $L$.}\label{tab:partial}
\footnotesize
\setlength{\tabcolsep}{3pt}
\begin{tabular}{@{}lccc@{}}
\toprule
Feedback & Regret & $\Delta$ to full & $L$ \\
\midrule
Full & $0.028 \pm 0.010$ & & $0.88 \pm 0.07$ \\
Ask-reveals & $0.034 \pm 0.008$ & $+0.007 \pm 0.014$ & $0.71 \pm 0.12$ \\
Strict bandit & $0.044 \pm 0.028$ & $+0.016 \pm 0.028$ & $0.54 \pm 0.30$ \\
\ \ + $\epsilon$-greedy & $0.045 \pm 0.011$ & $+0.017 \pm 0.011$ & $0.54 \pm 0.27$ \\
\botrule
\end{tabular}
\end{table}

Partial feedback raises regret moderately, and the differences vary considerably across seeds. As shown in Table~\ref{tab:partial}, labels only where asking reveals them, which amount to $205 \pm 2$ ask labels instead of $350$, raise regret by $0.007$ ($24\%$ relative), and the Saturday-fruit habit is still learned ($L = 0.71$). Strict bandit feedback more than doubles the mean cost, and $\epsilon$-greedy exploration does not recover it. The loop does not collapse into always asking. Under strict bandit feedback, act labels make up $53\%$ of the collected data, because the threshold rule acts on a growing share of scenarios from the second round on. On a longer 15-round stream the ordering is the same (full $0.030$, ask-reveals $0.038$, strict bandit $0.066$). The tabular baseline was not rerun under partial feedback.

\end{appendices}

\bibliography{sn-bibliography}

\end{document}